\documentclass[letterpaper, 10 pt, conference]{ieeeconf}  %

\IEEEoverridecommandlockouts                              %

\usepackage{comment}
\usepackage[english]{babel}

\usepackage{graphicx}
\usepackage{animate}
\usepackage{epsfig} 				%
\usepackage{epstopdf}

\usepackage{listings}
\usepackage{color}
\usepackage{nameref}
\usepackage{hyperref}
\usepackage{amsmath}	 			%
\usepackage{amssymb}  				%

\usepackage{dsfont}			%
\usepackage{mathtools}

\usepackage{epigraph}
\usepackage{lscape}
\usepackage[]{nomencl}				%
\usepackage{algorithm}
\usepackage{algorithmic}
\usepackage{multicol}
\usepackage{multirow}
\usepackage{etoolbox}

\usepackage{caption}
\usepackage{subcaption}
\usepackage{wrapfig}

\usepackage{siunitx}

\usepackage{floatflt}

\usepackage{url}

\let\labelindent\relax
\usepackage{enumitem}

\usepackage[labeled]{multibib}
\newcites{A}{REFERENCES}
\usepackage{booktabs}
\usepackage{threeparttable}
\hypersetup{hidelinks}

\newcommand{\email}[1]{\href{mailto:#1}{\nolinkurl{#1}}}

\renewcommand{\sec}[1]{Section~\ref{#1}}
\newcommand{\fig}[1]{Fig.~\ref{#1}}

\newcommand{\tab}[1]{Table~\ref{#1}}

\newcommand{\titlelong}[0]{Fast Touch Processing via Tactile Token Pruning}
\newcommand{\website}[0]{\url{https://github.com/lasr-lab/tactile-token-pruning}} %

\newcommand{\ttp}[0]{TTP}

\newcommand{\maxtokenreduc}[0]{88}

\newcommand{\citet}[1]{\cite{#1}}
\newcommand{\citep}[1]{\cite{#1}}

\title{\LARGE \bf \titlelong}

\author{Max Haufe$^*$, Christian Mayr$^\dagger$, and Roberto Calandra$^\dagger$%
\thanks{All authors are with TU Dresden, Germany.}
\thanks{$^{*}$Corresponding author: \texttt{mhaufe@lasr.org}}		%
\thanks{$^{\dagger}$Equal supervision.}
\thanks{This work was partly supported by BMFTR in the DAAD project 57616814 (SECAI, School of Embedded Composite AI), by the project GeniusRobot (01IS24083) funded by the Federal Ministry of Research, Technology and Space (BMFTR), by BMFTR under the Robotics Institute Germany (RIG), and by the German Research Foundation (DFG) under the Cluster of Excellence CARE: Climate-Neutral And Resource-Efficient Construction (EXC 3115, project number 533767731).}%
}

\begin{document}

\maketitle
\thispagestyle{empty}
\pagestyle{empty}

\begin{abstract}
	Vision Transformers (ViTs) are increasingly used for processing touch. %
A standard ViT processes an image as a sequence of patch tokens; however, not every patch contains useful tactile information.
This motivates our work: can we accelerate ViTs by pruning uninformative tokens?
To this end, we propose Tactile Token Pruning~(\ttp{}) for tactile ViTs. 
By subtracting the no-contact reference from the current image and applying Otsu’s method, \ttp{} automatically determines which tokens to prune or retain before the first transformer block.
This avoids manually chosen thresholds or retention rates. 
We evaluate our approach on four tactile downstream tasks and across multiple ViT model sizes.
Experimental results show that up to \maxtokenreduc\% of the input tokens can be pruned while largely retaining task performance, substantially reducing computation and end-to-end inference latency.
On an NVIDIA Jetson AGX Xavier, \ttp{} achieves an inference speedup of $3.5\times$ on the largest evaluated ViT backbone compared with a standard, unpruned ViT.
We envision touch processing in future robotic systems becoming increasingly local and decentralized, with \ttp{} providing a step toward more efficient on-device tactile computation.
Code is available at: \website{}

\end{abstract}

\section{INTRODUCTION}
\label{sec:introduction}

	Vision-based tactile sensors~(VBTS) are widely used in robotics to digitize touch~\citep{yuan2017gelsight, ward2018tactip, lambeta2020digit}.
VBTS encode physical interactions as dense images, allowing tactile perception to benefit from advances in computer vision.
In particular, Vision Transformers~(ViTs)~\citep{dosovitskiy2020image} have become increasingly common for touch processing, including recent approaches for tactile representation learning~\citep{higuera2024sparsh, yang2024binding, feng2025anytouch}.
A standard ViT divides an image into patches and processes the resulting sequence of tokens through a stack of transformer blocks.
Processing fewer tokens reduces computation throughout these blocks: the cost of self-attention grows quadratically with the sequence length~\citep{vaswani2017attention}, while the feed-forward operations scale linearly. 
To reduce this cost, existing approaches for efficient ViTs typically identify redundant tokens using general-purpose mechanisms, such as learned importance predictors~\citep{sah2024token,rao2021dynamicvit} or similarity-based token merging~\citep{bolya2022token}. %
Designed for general vision tasks, these methods rely on information contained in the input or intermediate feature representations to determine which tokens can be removed or merged.

In touch, and VBTS in particular, physical interactions are inherently local: contact typically deforms only part of the elastomer, leaving the remaining area largely unchanged.
An image captured without contact provides a reference of the undeformed elastomer.
Because touch is local, comparing a tactile reading against this reference yields large differences where contact occurs and small changes elsewhere.
This change captures the tactile interaction. 
Therefore, our intuition is that the unchanged regions of the image, more precisely the corresponding patches, do not need to be processed and can be identified before the first transformer block.

\begin{figure}[t]
  \centering
  \includegraphics[width=\linewidth]{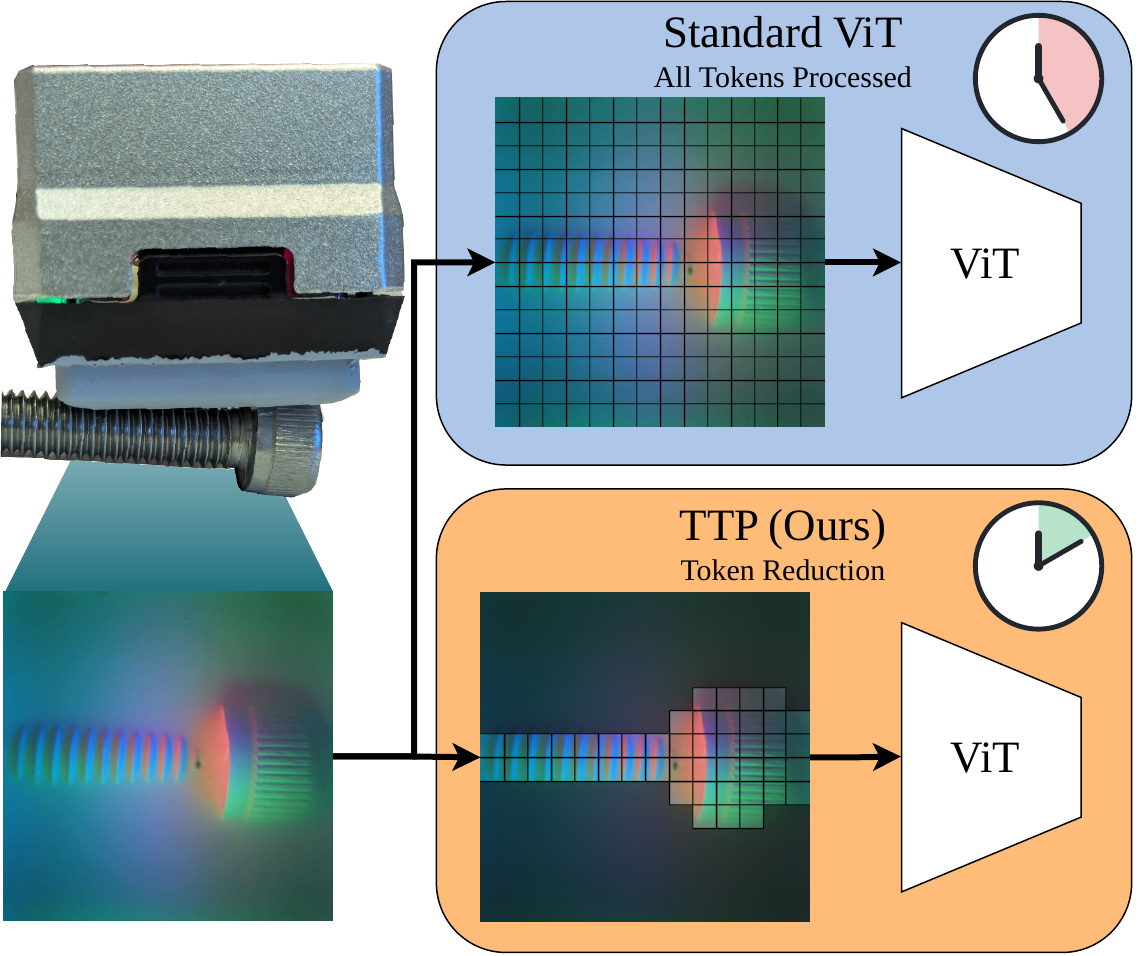}
  \caption{
    A standard ViT processes all tokens, including those without contact information.
    Instead, \ttp{} prunes background tokens before the transformer blocks, thus reducing the number of tokens processed.
    As a result, \ttp{} achieves a speedup of up to $3.5\times$ over a standard ViT.
  }
  \label{fig:intro}
\end{figure}

\begin{figure*}[t]
  \centering
  \includegraphics[width=\linewidth]{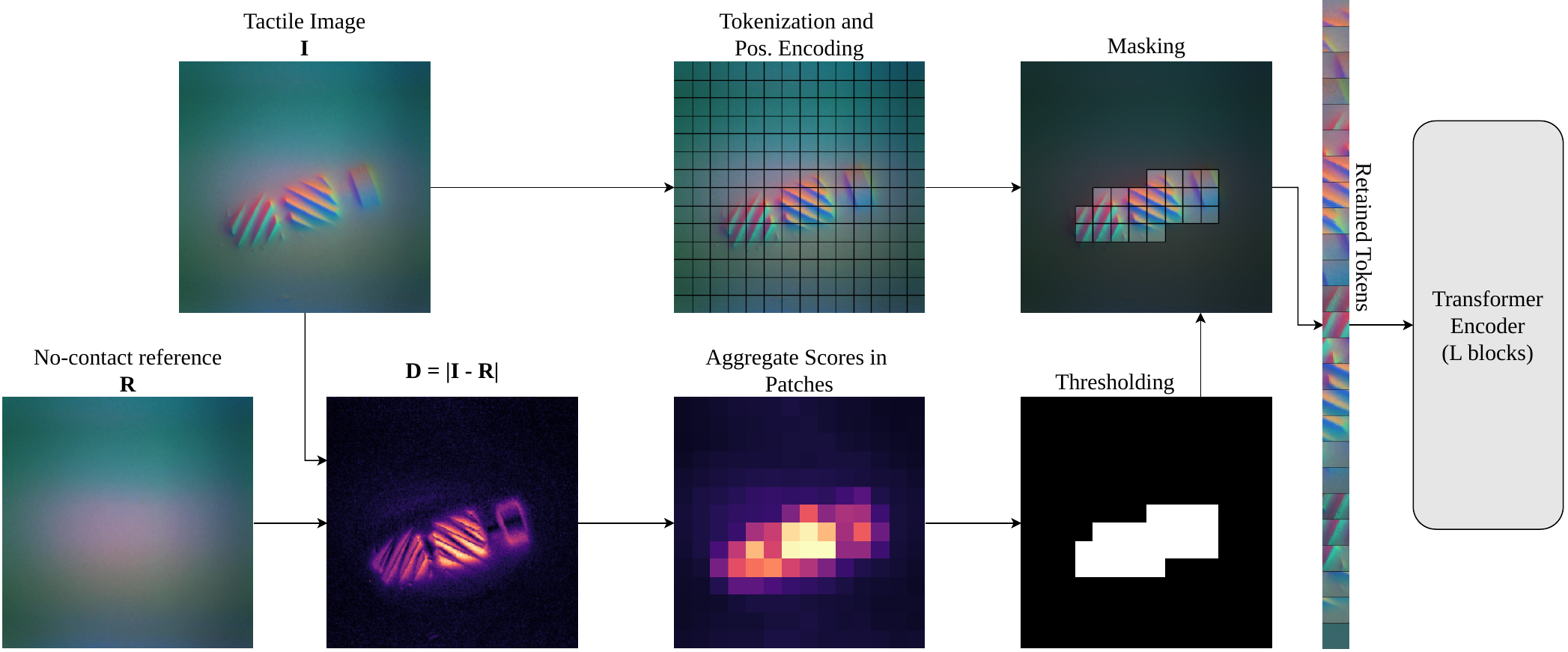}
  \caption{
  Overview of \ttp{}.
  Given a tactile image $I$ and the no-contact reference $R$, we compute their absolute difference image $D$ and aggregate the change over the ViT patch grid.
  Otsu's thresholding algorithm~\cite{otsu1979threshold} separates patches with low change from patches with high change without requiring a manually chosen threshold or a fixed token keep rate. 
  Tokens which exhibit high change are retained whereas tokens with low change are compressed into a single token before the first transformer block.
  Tactile images are from the dataset by~\cite{gupta2025sensor}.}  
  \label{fig:method}
\end{figure*}

Based on this intuition, we introduce \textbf{Tactile Token Pruning~(\ttp{})}, a lightweight token pruning method for vision-based tactile sensing.
\ttp{} compares the current tactile observation to the sensor's no-contact reference and uses the resulting difference image to determine which patches to retain.
To separate changed from unchanged patches, we apply Otsu's thresholding~\citep{otsu1979threshold}.
Unlike existing token reduction methods that rely on a manually chosen threshold or fixed retention rate, \ttp{} selects this threshold automatically, allowing the number of retained tokens to adapt to each input.
Pruning is applied immediately after patch embedding, so only the retained tokens are processed by the transformer blocks.
\fig{fig:intro} illustrates the difference between processing an image with a standard ViT and \ttp{}.
We evaluate \ttp{} on four tactile tasks: object classification, pose estimation, force estimation, and grasp stability prediction.
At matched token counts, \ttp{} generally outperforms random pruning, fixed-threshold pruning and the method of Ruan et al.~\cite{ruan2026efficient}.
Overall our contributions are:
\begin{itemize}[leftmargin=*]
  \item We introduce \ttp{}, a computationally lightweight and physically grounded token-pruning approach that exploits the no-contact reference of VBTS to remove low-change tokens before the first transformer block. Unlike many other approaches for efficient transformers, \ttp~does not require a manually chosen pruning or retention rate.  %
  \item We empirically evaluate the approach across four tactile downstream tasks: object classification, pose estimation, force estimation, and grasp stability prediction. 
  \item We measure the resulting end-to-end inference latency on NVIDIA Jetson AGX Xavier. 
\end{itemize}

\section{RELATED WORK}
\label{sec:related}

	\begin{figure*}[t]
  \centering
  \includegraphics[width=\linewidth]{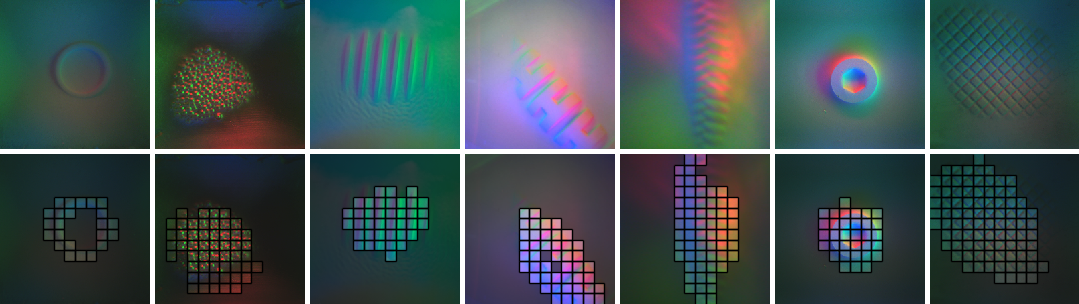}
  \caption{
  Examples of \ttp{} applied to images across seven tactile sensors from the dataset in~\cite{gupta2025sensor}.
  Highlighted patches (bottom row) are retained as patch tokens while the remaining patch tokens are averaged into a single background token.
  The number of retained tokens adapts per input, pruning more tokens when contact regions are small.
  This directly reduces compute.
  }
  \label{fig:qualitative}
\end{figure*}

\textbf{Touch Processing.} 
Vision-based tactile sensors support a range of perception and manipulation tasks, including grasping~\cite{calandra2018more, nakahara2025learning}, slip detection~\cite{higuera2024sparsh, li2018slip}, force estimation~\cite{higuera2024sparsh, shahidzadeh2025feelanyforce}, pose estimation~\cite{higuera2024sparsh,gupta2025sensor}, and
object or material recognition~\cite{yuan2018active, bohm2024matters, gupta2025sensor}.
The tactile measurements these sensors produce are images, enabling tactile processing to adapt methods from the computer vision community.
Early and task-specific methods largely relied on CNNs~\cite{calandra2018more,calandra2017feeling,yuan2018active,nakahara2025learning, li2018slip} whereas recent general purpose representation learning models adopt transformer-based encoders~\cite{vaswani2017attention, dosovitskiy2020image,higuera2024sparsh,zhao2024transferable,gupta2025sensor}. 
Although the training frameworks and objectives for these models differ, %
they generally process a dense grid of image patches for each tactile frame or a set of tactile frames. %

A no-contact image provides a reference for the sensor's baseline appearance.
Existing work primarily uses the reference image for calibration, preprocessing or enhancing representation invariance~\cite{yuan2017gelsight,higuera2024sparsh,gupta2025sensor}. %
Concurrent work~\cite{jiang2026caat} uses the reference image to improve downstream policy learning by zeroing out tokens after the encoder which have high similarity to tokens produced when passing the reference image through the encoder. 
Because masking occurs after the encoder and tokens are set to zero, not removed, neither encoder nor downstream policy computations are reduced.

\textbf{Token Reduction for Vision Transformers.}
Token reduction reduces computation in transformer blocks by shortening the sequence the model processes.
Several methods progressively reduce tokens within the encoder.
DynamicViT~\citep{rao2021dynamicvit} learns lightweight predictor networks that estimate the importance of each token and progressively removes tokens under a prescribed retention rate. %
A-ViT~\citep{yin2022vit} learns when individual tokens should be halted inside the transformer without enforcing a fixed retention rate. %
EViT~\citep{liang2022not} retains a prescribed number of tokens by ranking patch tokens with respect to their attentiveness to the class-token and fusing low-scoring patches into one token. %
ToMe~\citep{bolya2022token} progressively merges tokens with a fixed rate in each layer based on their cosine similarity. 
It can be applied to pretrained ViTs without additional training.
These approaches reduce computation in ViTs, although the resulting wall-clock gain depends on the size of the backbone, reduction overhead, deployment hardware and total sequence length.
Other methods reduce tokens before the first transformer layer. 
BAViT~\cite{sah2024token} employs a predictor model to separate foreground from background, keeping only the foreground patches.
Dyna-ViT~\cite{rubab2026dyna} ranks patches by a proxy saliency metric and only keeps the top-$k$ patches. %
Token reduction has also been considered for tactile sensing.
Token reorganization similar to EViT~\cite{liang2022not} has been used for slip detection~\cite{chaowen2025efficient}.
Ruan et al.~\cite{ruan2026efficient} combine visuo-tactile representation learning with token pruning before the tactile encoder.
Patches are ranked by the average of their normalized brightness and saturation and a prescribed rate of the highest-ranked patches is retained.

\section{TACTILE TOKEN PRUNING}  %
\label{sec:approach}

	\ttp~uses the difference between a tactile image and its no-contact reference to select patch tokens before the first transformer block.
The method consists of patch scoring, automatic threshold selection, and aggregation of the remaining tokens, as illustrated in \fig{fig:method}. 

\subsection{Reference-Based Token Selection}

Given a tactile image $I$ and the sensor's no-contact reference $R$, we compute the absolute pixel-wise difference $D = |I-R|$.
This requires preprocessing to be consistent across the two images.
We average the absolute differences separately within each RGB channel for each patch.
We then combine these channel averages using standard RGB-to-grayscale weights of $0.299$, $0.587$, and $0.114$ for red, green, and blue, respectively, to obtain a scalar patch score.
A larger score indicates a greater difference from the no-contact reference.
A natural approach is to retain all patches above a fixed scalar threshold.
However, this threshold may require calibration with respect to different sensors or datasets.
Our default method instead employs Otsu's binary thresholding~\cite{otsu1979threshold}, which selects a threshold $t^*$ that maximizes the between-class variance
\begin{equation*}
t^* = \arg\max_{t} \; \omega_0(t)\,\omega_1(t)\,\bigl(\mu_0(t) - \mu_1(t)\bigr)^2,
\end{equation*}
where $\omega_0(t), \omega_1(t)$ and $\mu_0(t), \mu_1(t)$ are the class probabilities and mean scores of the two classes ($\le t$ and $> t$).
We retain all patches with a score above $t^*$.
Both the threshold and the number of retained patches are therefore determined separately for each input, without a manually selected threshold or a prescribed retention rate.
Thus, a large tactile interaction may retain many patches whereas a small interaction may retain substantially fewer.
To provide a control knob over retention, we introduce an optional parameter $\beta \in [-1,1]$ that adjusts the retained count according to
\begin{equation*}
K_\beta =
\begin{cases}
(1-\beta)K, & \text{if}\, \beta \geq 0\,,\\
K-\beta(N-K),  & \text{if}\, \beta < 0\,,
\end{cases}
\end{equation*}
where $K$ is the number of patches retained by Otsu's method and $N$ is the total number of patches. Positive $\beta$ reduces retention, negative $\beta$ increases it and $\beta=0$ corresponds to standard Otsu thresholding.
\fig{fig:qualitative} shows examples of token selection across seven tactile sensors for $\beta=0$.

\subsection{Input Token Sequence Construction}

First, we compute all patch embeddings and add their positional encodings. 
Tokens selected to retain are kept unchanged and therefore retain their positional encodings.
We average the pruned patch tokens into a single background token which summarizes the low-change regions of the tactile image.
Because aggregation is performed after positional encodings are added, the positional encodings of the discarded tokens are included in the background token.
Finally, the transformer input consists of the prepended \texttt{[CLS]} token, the retained patch tokens and, if any tokens were pruned, the background token.
For an image with $N$ patch tokens, retaining $K<N$ patches therefore yields exactly $K+2$ input tokens, compared with $N+1$ for a standard ViT.

\subsection{Batched Execution and Computational Cost}
Because the number of retained tokens depends on the input, samples within the same batch can produce sequences of different lengths.
During batched training, we pad all sequences to the length of the longest sequence in the batch and mask the padded positions in self-attention so they cannot influence valid tokens.
The transformer blocks therefore process the padded sequence length for every sample in the batch.
Consequently, for batch size one, no padding is required.
The overhead introduced by \ttp~consists of pixel-wise subtraction, patch-wise averaging and Otsu's thresholding.
The no-contact reference is only used for patch scoring and is not encoded by the ViT.
Because all patch embeddings are computed before token selection, \ttp~does not reduce the cost of the patch-embedding layer.
For batch size one, reducing the sequence from $N+1$ to $K+2$ tokens reduces the quadratic self-attention term from 
$\mathcal{O}(N^2)$ %
to 
$\mathcal{O}(K^2)$  %
when $K<N$.
The computational cost of the QKV and output projections as well as feed-forward networks decreases linearly with sequence length.

\section{EXPERIMENTAL RESULTS} %
\label{sec:result}
 
	\begin{figure*}[t]
  \centering 
  \includegraphics[width=\linewidth]{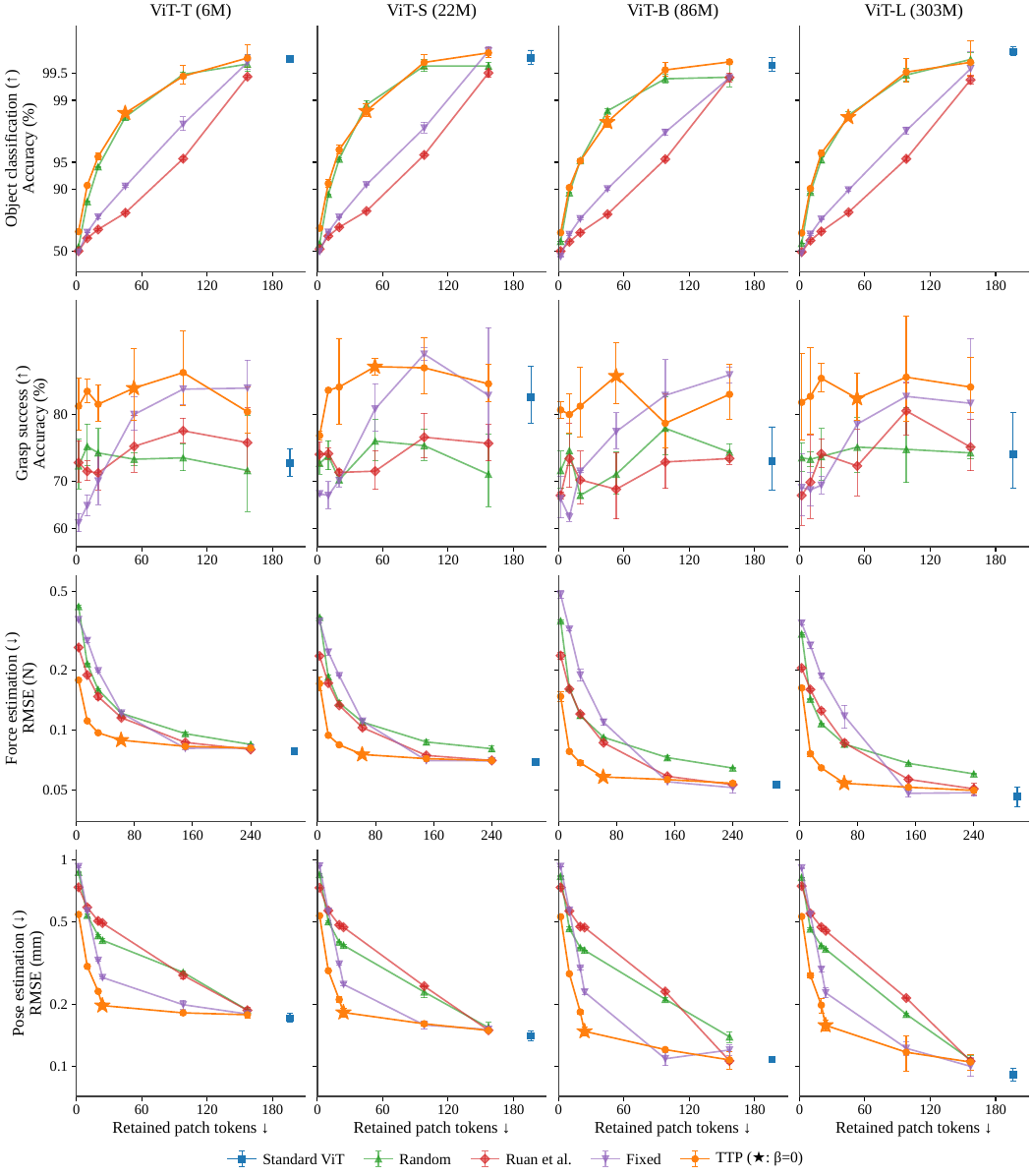} %
  \caption{
    Task performance (log scale) versus mean number of retained patch tokens for object classification, grasp stability prediction, force estimation and pose estimation across four different model sizes.
    Results show the mean and standard deviation over three random seeds. 
    As listed in \tab{tab:datasets}, force estimation images yield 300 patch tokens, whereas all other tasks yield 196.
    While no method performs best at every pruning budget, \ttp{} occupies much of the Pareto frontier.
  }

  \label{fig:all_tasks}
\end{figure*}

\begin{figure*}[t]
  \centering
  \includegraphics[width=\linewidth]{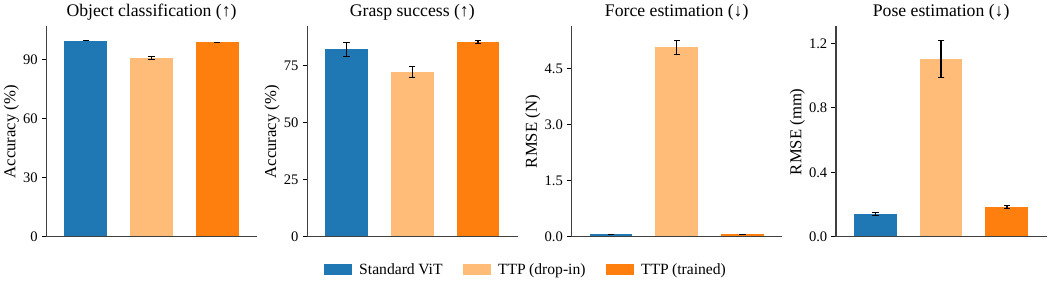}  
  \caption{
    Effect of applying \ttp{} ($\beta=0$) only during inference to standard ViT-Small models.
    We compare a standard ViT, inference-only application of \ttp{} to the standard ViT (drop-in) and a model trained with \ttp{}.
    Results show the mean and standard deviation over three random seeds.
    Applying \ttp{} only at inference time substantially degrades performance, highlighting the need for ViTs to adapt to pruned token sequences during training.
    }
  \label{fig:drop_in}
\end{figure*}

\subsection{Experimental Setup}
\label{sec:experiment-setup}
We evaluate \ttp{} on four downstream tasks: object classification, grasp stability prediction, force estimation and pose estimation using ViT-Tiny, ViT-Small, ViT-Base and ViT-Large.
Dataset specifications are in \tab{tab:datasets}.
We compare \ttp{} with a standard ViT and three pruning baselines: random patch selection, pruning with a fixed scalar threshold and our reimplementation of the brightness-saturation scoring criterion proposed by Ruan et al.~\cite{ruan2026efficient}\footnote{
  The authors did not share code or pseudocode upon request.
  We therefore reimplemented the method based on the published description.
}. 
The standard ViT processes all patch tokens.
Fixed-threshold pruning uses the same reference-based patch scores as \ttp{} but replaces Otsu's adaptive threshold with a fixed scalar threshold.
All pruning methods are applied during both training and evaluation and use the same background-token mechanism, which averages all pruned patch tokens into a single token.
We compare the pruning methods at two sets of operating points.
First, we evaluate the default \ttp{} setting ($\beta=0$), which determines retention automatically, and match each pruning baseline to \ttp{}’s retention rate for each task.
Second, we evaluate all pruning methods at target mean retention rates of ${1,5,10,50,80}\%$.
The methods reach these targets differently.
Random pruning and the Ruan et al. scoring baseline retain the prescribed fraction of patches in each image.
For fixed-threshold pruning and \ttp{}, we instead calibrate the scalar threshold and $\beta$, respectively, to achieve the target retention rate on average across images; the number of retained patches varies between images. 

We initialize the ViT backbones with ImageNet-pretrained weights~\cite{deng2009imagenet} from the timm~\cite{rw2019timm} library and use a patch size of $16\times16$ pixels.
For each pruning configuration, we train a separate model for 50 epochs with batch size 64 on an NVIDIA H100 GPU using AdamW with weight decay $0.05$, an initial learning rate of \num{1e-6}, a peak learning rate of \num{5e-5}, five warmup epochs, and cosine decay to zero.
For each run, we select the checkpoint with the best validation performance according to the metric reported for that task and evaluate it on the test set.
We report the mean and standard deviation over three runs with seeds $\{41,42,43\}$.
The prediction head is attached to the \texttt{[CLS]} token.

\begin{table}[t]
  \centering
  \caption{Downstream datasets used for evaluation.
    Token counts assume a patch size of 16 and exclude the \texttt{[CLS]} token.
    Grasp success classification encodes two tactile images separately.}
  \label{tab:datasets}
  \small
  \setlength{\tabcolsep}{3pt}
  \begin{tabular}{lccc}
    \toprule
    Dataset                                         & Task        & Resolution       & Tokens \\ %
    \midrule
    SITR Object~\cite{gupta2025sensor}              & Object cls. & $224 \times 224$ & 196    \\ %
    SITR Pose~\cite{gupta2025sensor}                & Pose est.   & $224 \times 224$ & 196    \\ %
    FeelAnyForce~\cite{shahidzadeh2025feelanyforce} & Force est.  & $320 \times 240$ & 300    \\ %
    Feeling of Success~\cite{calandra2017feeling}   & Grasp cls.  & $224 \times 224$ & 196    \\ %
    \bottomrule
  \end{tabular}
\end{table}

\subsection{Evaluation on Downstream Tasks}
\label{sec:downstream_tasks}

\fig{fig:all_tasks} compares downstream task performance against the mean number of retained tokens.
Across the four tasks, \ttp{} retains approximately 12--27\% of patch tokens and generally achieves superior or competitive performance compared with the other pruning methods.

\noindent\textbf{Object Classification.}
We evaluate classification of 20 objects using the SITR dataset~\cite{gupta2025sensor}, which contains tactile images from seven sensors.
We follow the supplied train-test split, with 800 training and 200 test frames per sensor-object pair and reserve the last 200 training frames for validation.
The dataset supplies a no-contact reference.
At $\beta=0$, \ttp{}
retains approximately 23\% of patch tokens and beats the baseline by Ruan et al.~\cite{ruan2026efficient} at all token budgets across the four evaluated model sizes.
Overall, the random baseline and \ttp{} perform best.

\noindent\textbf{Grasp Stability Prediction.}
We use the Feeling of Success dataset~\cite{calandra2017feeling}, which contains 9,269 grasps of 106 objects recorded using two GelSight sensors mounted on a parallel-jaw gripper.
The objective is to predict grasp success from the two tactile images captured during grasping.
We encode these images separately, concatenate their \texttt{[CLS]} representations, and apply a linear classification head.
The images captured before grasping serve as the references for patch scoring.
We use the object-level data split adopted in prior work~\cite{yang2024binding,feng2025anytouch}. %
At $\beta=0$, \ttp{}  %
retains approximately 27\% of patch tokens and beats the standard ViT.
Across all four evaluated model sizes, \ttp{} outperforms random pruning and the Ruan et al. baseline at every evaluated token budget.
\ttp{} and fixed-threshold pruning define the Pareto frontier, with \ttp{} consistently outperforming all baselines at retention rates below $50\%$.

\noindent\textbf{Force Estimation.}
We evaluate force prediction from a single tactile image using FeelAnyForce~\cite{shahidzadeh2025feelanyforce} and follow the supplied training, validation, and test splits.
The dataset provides both raw and background-subtracted tactile images. 
The ViT takes the raw image, while \ttp{} scores patches on the background-subtracted image using its no-contact RGB value of $(127,127,127)$ as the reference.
The model is trained with an L1 loss.
For force estimation, \ttp{} with $\beta=0$ %
retains approximately 21\% of patch tokens.
Across all four evaluated model sizes, \ttp{} consistently outperforms all pruning baselines at retention rates below 50\%, occupying most of the Pareto frontier.
At retention rates of 50\% and above, fixed-threshold pruning and the Ruan et al. baseline~\cite{ruan2026efficient} become competitive.
The standard ViT-L baseline achieves the lowest overall error.

\noindent\textbf{Pose Estimation.}
We use the SITR pose dataset~\cite{gupta2025sensor}, which includes four sensors and six indenters, to predict the absolute three-dimensional position of an indenter from a tactile image.
We follow the supplied train-test split and reserve the last 200 training samples for validation.
We train using an MSE loss.
The dataset provides a no-contact reference image.
At $\beta=0$, \ttp{} %
retains approximately 12\% of patch tokens.  %
Across the four evaluated model sizes and token budgets, \ttp{} occupies most of the Pareto frontier.
The standard ViT-L baseline achieves the lowest overall error.

\begin{figure*}[t]
  \centering
  \includegraphics[width=\linewidth]{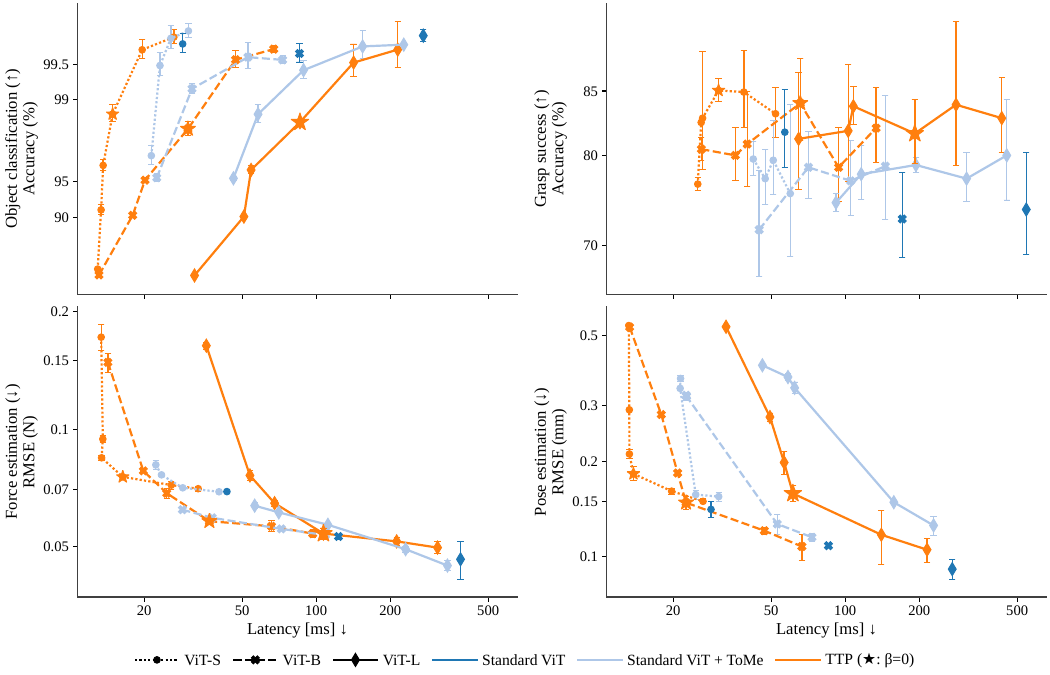}%
  \caption{
    Task performance (log scale) versus  inference latency (log scale) for standard ViT, ToMe and \ttp{} on four downstream tasks across three different ViT sizes.
    Latency is measured on an NVIDIA Jetson AGX Xavier with FP32 and a batch size of one.
    Latency measurements include the merging and pruning overhead introduced by ToMe and \ttp{}, respectively.
    For all tasks except object classification, \ttp{} occupies most of the Pareto frontier and reaches latency gains unavailable to ToMe.
  }
  \label{fig:latency}
\end{figure*}

\subsection{Can \ttp{} Be Applied Without Retraining?}
\label{sec:dropin}
Inspired by ToMe~\cite{bolya2022token}, which supports token reduction without retraining, we apply \ttp{} ($\beta=0$) only at test time to standard ViT-Small checkpoints from \sec{sec:downstream_tasks}.
We compare this setting to the standard ViT and training with \ttp{}.
We show the results in \fig{fig:drop_in}.
Compared with models trained using \ttp{}, object and grasp classification accuracy decrease by approximately 8 and 13 percentage points, respectively.
Force and pose estimation RMSE increase by approximately $67\times$ and $6\times$, respectively.
These results indicate that \ttp{} should be enabled during task training rather than applied only at inference time.

\begin{table}[t]
  \centering
  \caption{
    Relative speedup from \ttp{} ($\beta=0$) over the standard ViT for different model sizes with batch size one inference on NVIDIA Jetson AGX Xavier using FP32.
    Speedup is standard ViT latency divided by \ttp{} latency.
    For larger models, the speedup becomes more substantial.
  }
  \label{tab:speedups} 
  \begin{tabular}{lrrrrr}
    \toprule
    Model size & Object       & Grasp        & Force        & Pose         & Avg         \\
    \midrule
    ViT-S (22M) & $1.93\times$ & $1.86\times$ & $2.65\times$ & $2.07\times$ & $2.12\times$ \\
    ViT-B (86M) & $2.84\times$ & $2.60\times$ & $3.35\times$ & $3.79\times$ & $3.14\times$ \\
    ViT-L (303M) & $3.17\times$ & $2.84\times$ & $3.61\times$ & $4.44\times$ & $3.51\times$ \\
    \bottomrule
  \end{tabular}
\end{table}

\subsection{Inference Latency Measurements}
\label{sec:inference_sweep}
We investigate whether token reduction translates into lower inference latency and whether backbones equipped with \ttp{} outperform smaller standard ViT backbones or backbones with ToMe at comparable latency.
We evaluate ViT-Small, ViT-Base, and ViT-Large on the four downstream tasks on an NVIDIA Jetson AGX Xavier, FP32 precision and batch size one.
The measured latency includes pruning and merging overhead introduced by \ttp{} and ToMe.
As in \sec{sec:downstream_tasks}, we evaluate \ttp{} at $\beta=0$ and $\beta$ values calibrated to ${1,5,10,50,80}\%$ mean retention.
Both \ttp{} and ToMe are active during training.
Because ToMe progressively merges tokens within transformer blocks, and not before, we match its merge parameter $r$ to the mean FLOP count of \ttp{} for each $\beta$.
Note that  \ttp{} supports more aggressive token reduction: even at its maximum merging rate, ToMe cannot reach the FLOP counts achieved by \ttp{} at $5\%$ and $1\%$ mean retention.
\fig{fig:latency} shows that whether \ttp's token reduction provides a favorable performance--latency tradeoff is task-dependent.
For object classification, ToMe outperforms \ttp{} on ViT-Large, whereas \ttp{} outperforms ToMe on ViT-Small.
For grasp stability prediction, \ttp{} ($\beta=0$) improves mean accuracy over standard ViT while reducing latency at all three model sizes.
For force estimation, \ttp{} performs comparably to ToMe, and ViT-Base with \ttp{} achieves lower error and latency than standard ViT-Small.
For pose estimation, \ttp{} outperforms ToMe in both latency and task performance.

\begin{figure}[t]
  \centering
  \includegraphics[width=\linewidth]{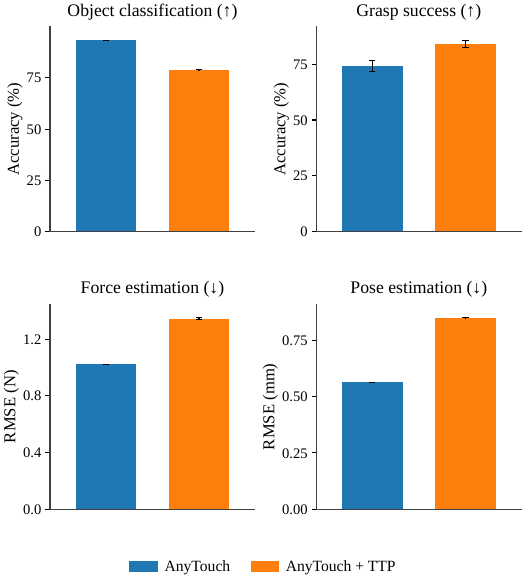}
  \caption{
    Linear probing of the frozen AnyTouch encoder with and without \ttp{} ($\beta=0$). 
    \ttp{} is unsuitable for a frozen pretrained encoder, degrading performance on three of four tasks.
  }
  \label{fig:replearn}
\end{figure}

\subsection{Linear Probing with a Frozen Tactile Encoder}
\label{sec:replearn}
We investigate whether adapting only the prediction head is sufficient to use \ttp{} with a pretrained tactile encoder by freezing the pretrained encoder and training a separate linear probe for each task, with and without \ttp.
When using \ttp, pruning is applied during both probe training and evaluation.
This differs from \sec{sec:dropin}, where both the encoder and the task head are reused without adaptation.
The linear probe is attached to the encoder's \texttt{[CLS]} token.
We use the universal sensor tokens for all inputs and follow the training recipe in \sec{sec:experiment-setup}, with a peak learning rate of \num{1e-3}.
We use AnyTouch's $224\times224$ input resolution and $14\times14$ patch size.
Force-estimation images are resized to this resolution.
The other tasks already use $224\times224$ images.
Results are shown in \fig{fig:replearn}.
Compared with standard AnyTouch, \ttp{} reduces object-classification accuracy by 14 percentage points, while grasp stability accuracy improves by 10 percentage points.
Force- and pose-estimation errors increase by 32\% and 51\%, respectively.
Thus, training a new linear probe does not recover the standard AnyTouch performance on three of the four evaluated tasks.

\section{Limitations and Future Work} %
A limitation of \ttp{} is its reliance on a single no-contact reference image.
Changes in sensor appearance caused by illumination variation or stray light can be mistaken for contact-induced changes, resulting in unnecessary token retention.
A more robust approach could use multiple no-contact reference images to estimate a per-pixel background distribution and identify deviations from it as interaction-induced changes.
Additionally, the computational benefits of \ttp{} are reduced for batched inference because varying token counts require padding.
Beyond these limitations, \ttp{} currently operates in the spatial domain.
Future work should focus on tactile temporal token merging to enable more efficient tactile processing of high-rate tactile data through both spatial and temporal token reduction.

\section{CONCLUSION}
\label{sec:conclusion}

	In this paper, we introduced \ttp{} to accelerate tactile ViTs by exploiting the spatial sparsity of vision-based tactile images.
Using the no-contact reference, \ttp{} identifies regions affected by interaction and prunes low-change background tokens before the first transformer block.
Across four downstream tasks and four ViT model scales, we demonstrated substantial token reductions of up to \maxtokenreduc\%.
On an NVIDIA Jetson AGX Xavier, \ttp{} speeds up inference by $3.5\times$ on the largest evaluated ViT backbone. 
Among pre-encoder pruning methods, \ttp{} achieves the strongest overall performance across all four downstream tasks. %
Compared with ToMe~\citep{bolya2022token}, \ttp{} outperforms it on two of the four evaluated tasks.
Moreover, \ttp{} unlocks higher speedups than are possible with ToMe.
However, \ttp{} requires backbone adaptation during training and cannot be applied solely at inference or with frozen pretrained representations.
These findings demonstrate that the spatial structure inherent to vision-based tactile sensing can be exploited to reduce computation in tactile transformers. 
This paves the way for low-latency deployment of ViT models on resource-constrained edge devices close to the fingertip for real-time tactile sensing.

\section*{ACKNOWLEDGMENT}

We thank the Zentrum für Informationsdienste und Hochleistungsrechnen~(ZIH) at TU Dresden for providing computing resources.
\textbf{AI use:}
We used OpenAI Codex with GPT-5.6 Sol and GPT-6 Astra %
to assist with code development for the method and experiments (Sections III–IV); the authors reviewed and tested all resulting code. %

\bibliographystyle{IEEEtran}
\bibliography{paper}

\clearpage
\appendices
\section{Distribution of retained patch tokens}

\begin{figure*}[t]
  \centering
  \includegraphics[width=\linewidth]{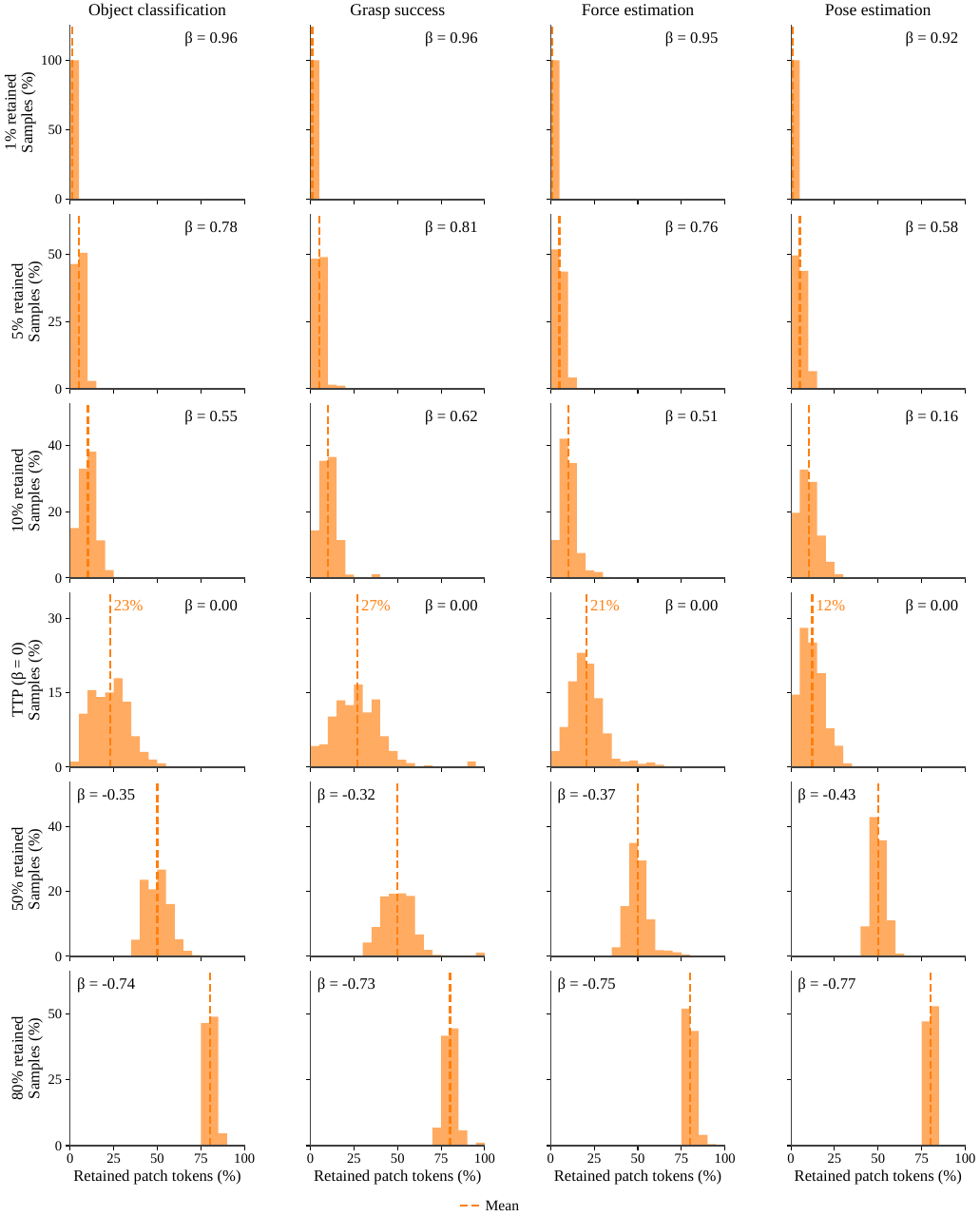}
  \caption{
    Distribution of per-image patch retention rates for \ttp~across the four downstream tasks. %
    All nonzero $\beta$ values are calibrated against the mean retention rates of ${1,5,10,50,80}\%$, respectively.}
  \label{fig:sparsity}
\end{figure*}

In \sec{sec:downstream_tasks}, we report how many tokens \ttp{} retains on average.
Because \ttp{} determines the number of retained tokens independently across samples, the number of tokens is different for each image.
\fig{fig:sparsity} shows how the fraction of retained tokens varies across images.

\section{Applying \ttp{} without retraining at all model sizes}

\begin{figure*}[t]
  \centering
  \includegraphics[width=\linewidth]{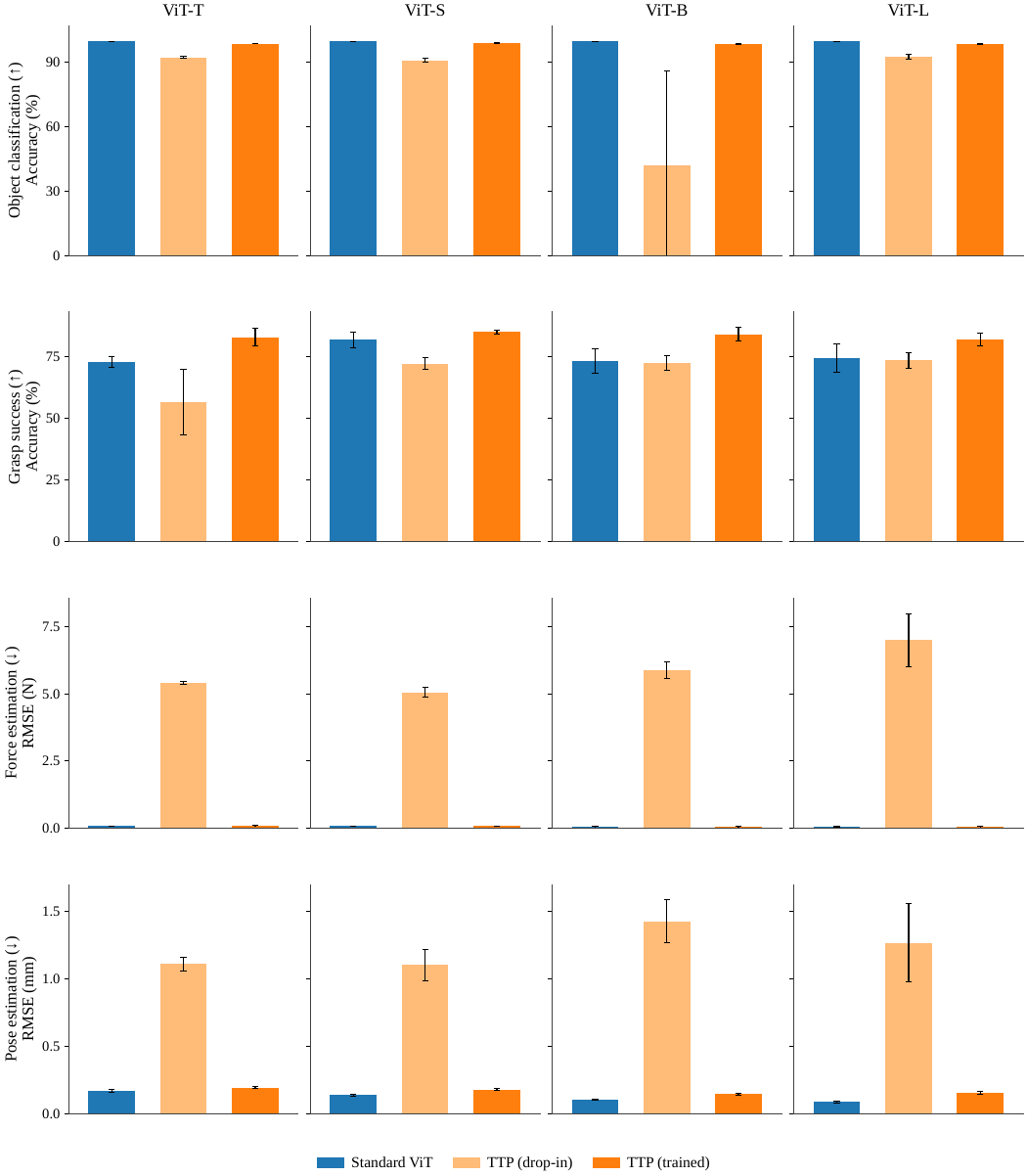}
  \caption{
    Effect of applying \ttp{} only during inference across all four ViT backbone sizes and downstream tasks.
    We compare a standard ViT, inference-only application of \ttp{} to the standard ViT (drop-in) and a model trained with \ttp{}.
    Results show the mean and standard deviation over three random seeds.
    Across all task--backbone combinations, applying \ttp{} only at inference time substantially degrades performance when compared to training with \ttp{}.
    }
  \label{fig:drop_in_full}
\end{figure*}

\fig{fig:drop_in_full} extends the comparison in \fig{fig:drop_in} from ViT-Small in \sec{sec:dropin} to all four backbone sizes.
Training with \ttp{} yields better performance than applying it only at inference at all task-backbone combinations.

\section{Effect of positional encodings}

\begin{figure*}[t]
  \centering
  \includegraphics[width=\linewidth]{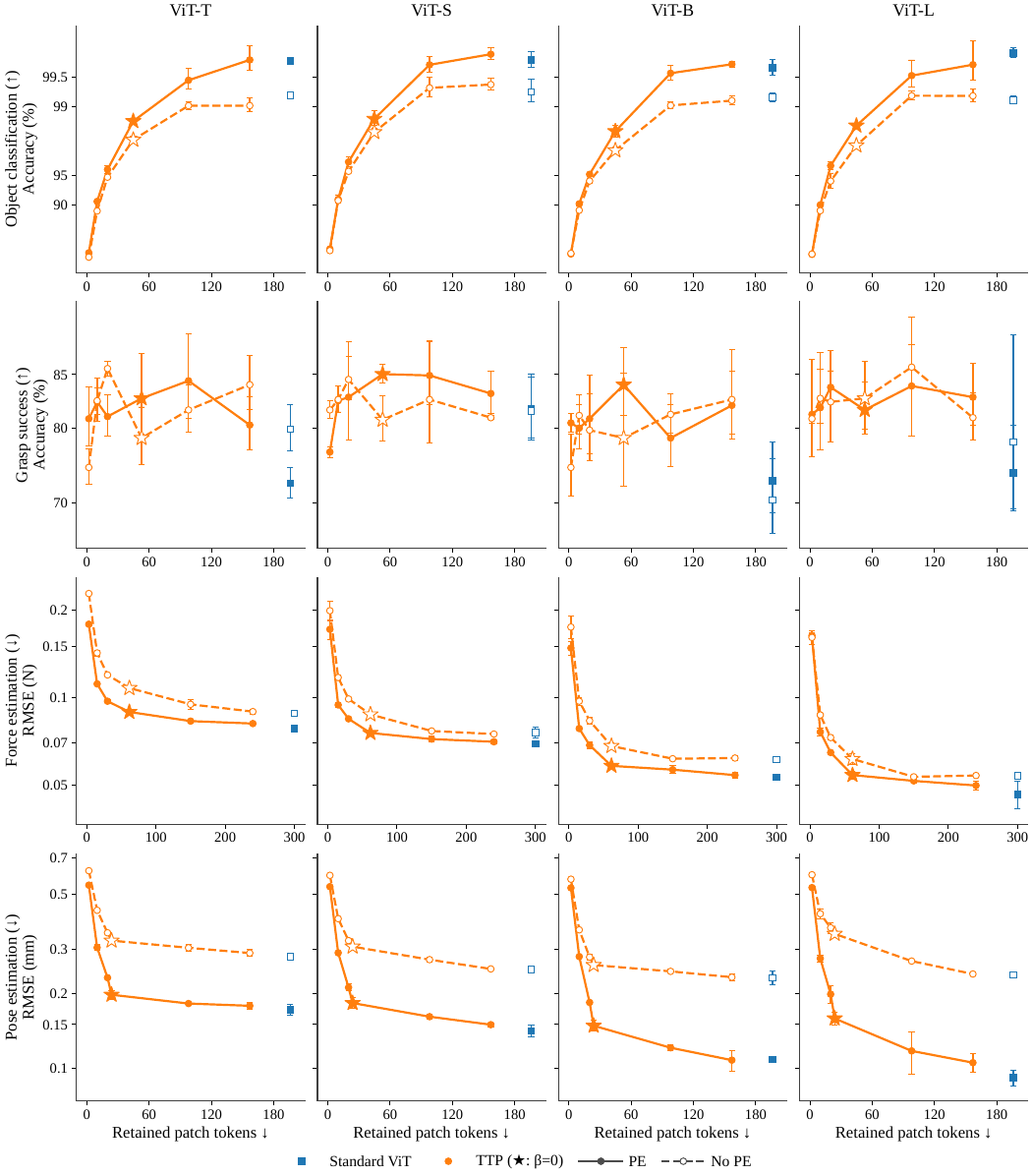}
  \caption{
    Task performance (log scale) versus mean number of retained patch tokens for four different model sizes across the four downstream tasks with and without the use of positional encodings.
    For all tasks except grasp success prediction, performance decreases without positional encodings with pose estimation showing the largest performance decrease. %
    Both \ttp{} and the standard ViT show similar behavior. %
    }
  \label{fig:pos_enc_ablation}
\end{figure*}

Patch tokens in vision transformers encode the position via positional encodings~\cite{dosovitskiy2020image}.
In the ViT implementation of the \texttt{timm}~\cite{rw2019timm} library, this positional encoding is learned and added to each token.
\ttp{} adds this positional encoding before pruning so each retained token carries the information about its original location.
We ablate over the use of positional encodings for standard ViTs and \ttp{} in \fig{fig:pos_enc_ablation}.

Removing positional embeddings slightly reduces object classification performance.
This is consistent with previous findings~\cite{dosovitskiy2020image}, \citeA{likhomanenko2021cape} on ImageNet~\cite{deng2009imagenet}.
Among the four tasks, removing positional encodings has the largest effect on pose estimation, likely because it requires contact localization.
Grasp success prediction shows no benefit from positional encodings.

\bibliographystyleA{IEEEtran}
\bibliographyA{paper}

\end{document}